\documentclass[journal]{IEEEtran}

\usepackage{cite}
\usepackage{multirow}
\usepackage{booktabs}
\usepackage{amsmath}
\usepackage{graphicx}
\usepackage{amssymb}
\usepackage{makecell}
\usepackage{amssymb}   
 \usepackage{soul}
\usepackage{pgfplots}
\usepackage{comment}
\pgfplotsset{compat=1.18}
\usepackage{tikz}
\usetikzlibrary{arrows.meta, positioning, calc, fit, backgrounds, decorations.pathreplacing}
\usetikzlibrary{shapes.geometric}
\usetikzlibrary{calc}

\ifCLASSINFOpdf
  
\else
 
\fi

\begin{document}

\tikzset{
  arrow/.style={
    ->,
    thick
  },
  residual/.style={
    ->,
    thick,
    rounded corners=8pt
  },
  block/.style={
    draw,
    rounded corners=4pt,
    thick,
    minimum width=2.8cm,
    minimum height=.75cm,
    align=center,
    fill=gray!40
  },
  block_train/.style={
    draw,
    rounded corners=4pt,
    thick,
    minimum width=2.8cm,
    minimum height=.75cm,
    align=center,
    fill=orange!40
  },
  block_frozen/.style={
    draw,
    rounded corners=4pt,
    thick,
    minimum width=2.8cm,
    minimum height=.75cm,
    align=center,
    fill=blue!40,
  },
  block_lora/.style={
    draw,
    rounded corners=4pt,
    thick,
    minimum width=2.8cm,
    minimum height=.75cm,
    fill=blue!40,
    path picture={
        \fill[orange!40]
        (path picture bounding box.north east) --
        ($(path picture bounding box.north east)+(-1.2cm,0)$) --
        (path picture bounding box.south east) --
        cycle;
    }
  },
  block_TF/.style={
    draw,
    rounded corners=4pt,
    thick,
    minimum width=2.8cm,
    minimum height=.75cm,
    align=center,
    left color=blue!40,
    right color=orange!40
  },
  block_partly/.style={
    draw,
    rounded corners=4pt,
    thick,
    minimum width=2.8cm,
    minimum height=.75cm,
    align=center,
    bottom color=gray!40,
    top color=orange!40
  },
  rectblock/.style={
    draw,
    thick,
    minimum width=3cm,
    minimum height=1cm,
    align=center
  },
  weightblock/.style={
    rectblock,
    fill=blue!40,
    text=black
  },
  smallblock/.style={
    rectblock,
    fill=yellow!40,
    minimum width=2cm,
    minimum height=0.5cm
  },
  trap/.style={
    draw,
    thick,
    trapezium,
    trapezium left angle=50,
    trapezium right angle=50,
    align=center,
    fill=orange!40,
    text=white
  },
  trapR/.style={
    draw,
    thick,
    trapezium,
    trapezium left angle=130,
    trapezium right angle=130,
    align=center,
    fill=orange!40,
    text=white
  },
  arrow/.style={
    -{Stealth[length=5pt]},
    thick
  },
  plus/.style={
    draw,
    thick,
    circle,
    minimum size=5mm,
    inner sep=0pt
  },
  dim/.style={
    <->,
    line width=0.45pt,
    >={Latex[scale=0.7]}
  },
   dim_patch/.style={
    <->,
    line width=0.45pt,
    >={Latex[scale=0.5]}
  },
  extension/.style={
    thin
  },
  dimlabel/.style={
    midway,
    fill=white,
    inner sep=1pt,
    font=\small
  }
}


\newcommand{\gridimage}[1]{%
\begin{tikzpicture}
    \path[use as bounding box] (-0.5,-0.3) rectangle (.95\textwidth, .95\textwidth);
    \node[anchor=
        south west,
        inner sep=0,
    ] (img) at (0,0)
        {\includegraphics[width=0.875\linewidth]{#1}};

    \begin{scope}[x={(img.south east)},y={(img.north west)}]

        \foreach \i in {0,...,13} {
            \pgfmathtruncatemacro{\labeli}{\i+1}

            \pgfmathsetmacro{\x}{(\i+0.5)/14}
            \draw (\x,1) -- ++(0,0.015);
            \node[font=\scriptsize,anchor=south] at (\x,1.005) {\labeli};

            \pgfmathsetmacro{\y}{1-(\i+0.5)/14}
            \draw (0,\y) -- ++(-0.015,0);
            \node[font=\scriptsize,anchor=east] at (-0.005,\y) {\labeli};
        }

        \foreach \i in {0,...,31} {
            \pgfmathtruncatemacro{\labeli}{\i+1}

            \pgfmathsetmacro{\x}{(\i+0.5)/32}
            \draw (\x,0) -- ++(0,-0.01);

            \pgfmathtruncatemacro{\r}{mod(\i,2)}
            \ifnum\r=0
                \node[font=\tiny,anchor=north] at (\x,-0.00) {\labeli};
            \fi

            \pgfmathsetmacro{\y}{1-(\i+0.5)/32}
            \draw (1,\y) -- ++(0.01,0);

            \ifnum\r=0
                \node[font=\tiny,anchor=west] at (1.0,\y) {\labeli};
            \fi
        }

    \end{scope}
\end{tikzpicture}
}

\title{Dual-Branch Adaptation of Geospatial Foundation Models for Satellite Image Time Series}

\author{Jan Philipps,~\IEEEmembership{Student Member,~IEEE,} Barış~Büyüktaş,~\IEEEmembership{Member,~IEEE,}
        and~Begüm~Demir,~\IEEEmembership{Senior Member,~IEEE}
        
\thanks{J. Philipps, B. Büyüktaş, and B. Demir are with the Faculty of Electrical Engineering and Computer Science, Technische Universität Berlin, Germany. B. Büyüktaş and B. Demir are also with the Berlin Institute for the Foundations of Learning and Data, 10587 Berlin, Germany. E-mail: j\_philipps@win.tu-berlin.de, baris.bueyuektas@tu-berlin.de, demir@tu-berlin.de.}
}

\markboth{Journal of \LaTeX\ Class Files,~Vol.~13, No.~9, September~2014}%
{Shell \MakeLowercase{\textit{et al.}}: Bare Demo of IEEEtran.cls for Journals}

\maketitle

\begin{abstract}
Satellite Image Time Series (SITS) provide rich temporal information for a wide range of remote sensing (RS) applications. Although recent Geospatial Foundation Models (GFMs) have demonstrated strong representation learning capabilities through large-scale self-supervised pretraining, their adaptation to SITS remains challenging due to their limited capability to model temporal content. To address this challenge, in this letter, we introduce a novel backbone-agnostic adaptation framework that extends pretrained GFMs to semantic segmentation of SITS. The proposed framework combines a foundation model branch that uses a lightweight temporal adaptation module to extract transferable spatial and spectral features with a temporal modeling branch that captures long-range dependencies. The complementary features extracted by both branches are integrated through a learnable feature fusion module and jointly optimized during fine-tuning. Due to its modular design, the proposed framework can incorporate different pretrained GFMs that process single-date images or SITS. Extensive experiments on the PASTIS and Sen4AgriNet benchmark datasets using three state-of-the-art GFMs demonstrate that the proposed framework consistently improves segmentation performance across different pretrained backbones, while introducing additional computational overhead. The code of the proposed framework is publicly available at https://git.tu-berlin.de/rsim/gfm-rs.
\end{abstract}


\IEEEpeerreviewmaketitle

\section{Introduction}

\IEEEPARstart{S}{atellite} Image Time Series (SITS) have become an increasingly important source of information for a wide range of remote sensing (RS) tasks (e.g., agricultural monitoring, land use and land cover mapping, and disaster monitoring) \cite{simoes2021satellite}. However, effective use of SITS remains a challenge due to irregular acquisition intervals, cloud contamination, and temporal variations in land cover \cite{stucker2023u}. These factors make it difficult to accurately model long-range temporal dependencies while maintaining robust representations. Consequently, developing deep learning (DL) methods capable of effectively exploiting the temporal dimension of SITS has become an important research direction \cite{fu2024remote}. To this end, numerous temporal modeling strategies have been proposed to effectively exploit the spatial, spectral, and temporal information contained in SITS, including recurrent neural networks, temporal attention mechanisms, and transformer-based architectures \cite{miller2024deep}. The transformer-based architectures have demonstrated superior capability in learning global temporal relationships through self-attention mechanisms, leading to significant improvements in SITS analysis \cite{aleissaee2023transformers}. Among them, dedicated temporal architectures such as TSViT explicitly model long-range temporal dependencies across complete image sequences and have established state-of-the-art performance for semantic segmentation of SITS \cite{tarasiou2023vits}. However, these models are typically trained from scratch and therefore cannot directly benefit from the transferable representations learned through large-scale self-supervised pretraining. 

In parallel, Geospatial Foundation Models (GFMs) have emerged as large-scale pretrained models that leverage unlabeled RS data to learn geospatial representations \cite{lu2025vision}. As a result, GFMs have achieved remarkable success in a wide range of RS tasks and have become the backbone of many recent RS image analysis methods \cite{mai2023opportunities}. Nevertheless, most existing GFMs are designed for single-date images or process only a limited number of temporal observations, limiting their ability to fully exploit the rich temporal information content available in complete SITS. Recent studies have attempted to bridge this gap through lightweight temporal adapters or parameter-efficient fine-tuning strategies. Although these approaches enable pretrained GFMs to process SITS, they typically lack a separate branch for modeling long-range temporal dependencies and therefore cannot fully exploit the complementary strengths of transferable pretrained representations.

To address this limitation, we introduce a novel backbone-agnostic adaptation framework that extends pretrained GFMs for semantic segmentation of SITS. The proposed framework leverages pretrained GFMs to extract powerful spatial and spectral representations, while a separate architecture models long-range temporal dependencies across the entire SITS. Their complementary capabilities are integrated within a unified dual-branch architecture. The foundation model branch incorporates a lightweight temporal adapter that enables GFMs pretrained to process individual images or a limited number of temporal observations to exploit information from all available observations. The temporal modeling branch explicitly models long-range temporal dependencies across complete SITS to produce complementary temporal representations. The feature representations extracted by both branches are subsequently aligned and fused through a learnable feature fusion module. This design allows the proposed framework to effectively combine pretrained semantic knowledge with explicit temporal modeling while maintaining high computational efficiency. Furthermore, due to its backbone-agnostic design, the framework can be readily integrated with different pretrained GFMs without requiring modifications to their underlying architectures. The effectiveness and general applicability of the proposed framework are demonstrated through experimental analyses conducted on the PASTIS and Sen4AgriNet SITS datasets.

\section{Proposed Framework}

\begin{figure}[t]
    \centering

    \resizebox{0.98\columnwidth}{!}{%
    \begin{tikzpicture}[
        node distance=0.38cm and 0.55cm
    ]


    \node[anchor=south] (summer) at (0,0)
      {\includegraphics[width=2.05cm]{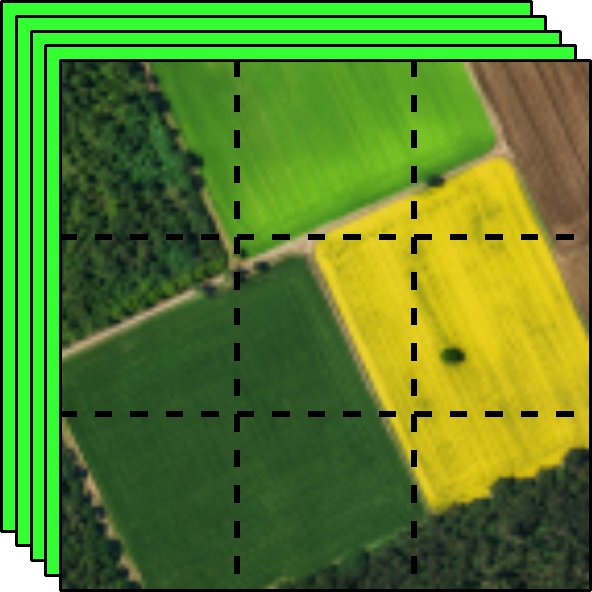}};

    \node[anchor=south east] (winter)
      at ($(summer.south west)+(-0.45,0)$)
      {\includegraphics[width=2.05cm]{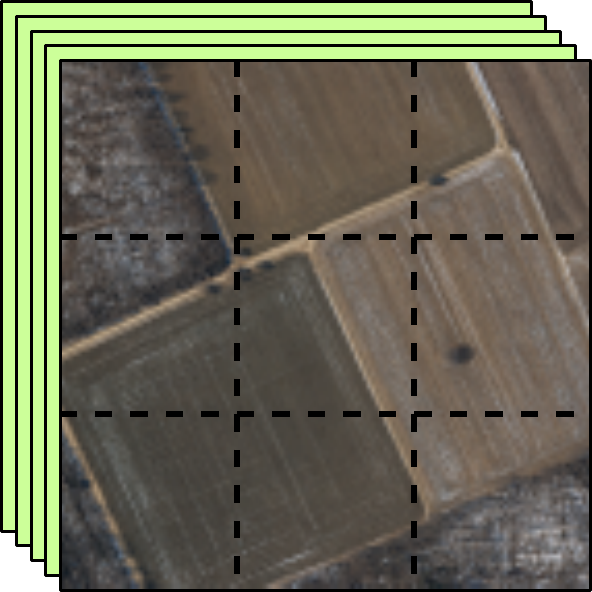}};

    \node[anchor=south west] (fall)
      at ($(summer.south east)+(0.45,0)$)
      {\includegraphics[width=2.05cm]{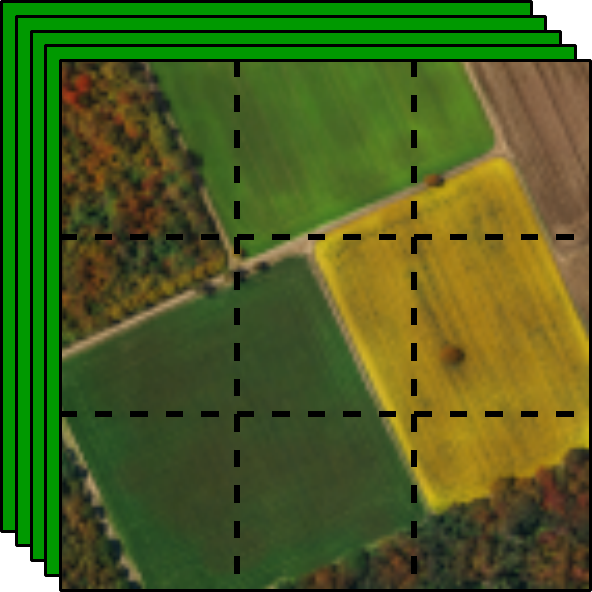}};

    \node[font=\small]
      at ($(winter.east)!0.58!(summer.west)$)
      {$\cdots$};

    \node[font=\small]
      at ($(summer.east)!0.58!(fall.west)$)
      {$\cdots$};


    \draw[
        ->,
        line width=0.4pt,
        >={Latex[length=1.5mm,width=1mm]}
    ]
      ($(winter.south west)+(0,-0.36)$)
      --
      ($(fall.south east)+(0,-0.36)$);

    \draw[line width=0.4pt]
      ($(winter.south)+(0,-0.31)$)
      --
      ($(winter.south)+(0,-0.41)$);

    \draw[line width=0.4pt]
      ($(summer.south)+(0,-0.31)$)
      --
      ($(summer.south)+(0,-0.41)$);

    \draw[line width=0.4pt]
      ($(fall.south)+(0,-0.31)$)
      --
      ($(fall.south)+(0,-0.41)$);

    \node[font=\tiny]
      at ($(winter.south)+(0,-0.55)$)
      {$t_1$};

    \node[font=\tiny]
      at ($(summer.south)+(0,-0.55)$)
      {$t_{T/2}$};

    \node[font=\tiny]
      at ($(fall.south)+(0,-0.55)$)
      {$t_T$};

    \node[
        font=\tiny,
        anchor=west
    ]
      at ($(fall.south east)+(-0.55,-0.50)$)
      {time};


    \draw[dim]
      ($(winter.south west)+(-0.05,0.10)$)
      --
      ($(winter.north west)+(-0.05,-0.30)$)
      node[
        dimlabel,
        midway,
        fill=white,
        inner sep=1.5pt,
        font=\tiny
      ] {$H$};

    \draw[dim]
      ($(winter.south west)+(0.28,-0.18)$)
      --
      ($(winter.south east)+(-0.10,-0.18)$)
      node[
        dimlabel,
        midway,
        fill=white,
        inner sep=1.5pt,
        font=\tiny
      ] {$W$};

    \draw[dim_patch]
      ($(winter.south east)+(0.025,0.15)$)
      --
      ($(winter.south east)+(0.025,0.62)$)
      node[
        dimlabel,
        midway,
        fill=white,
        inner sep=0.75pt,
        font=\tiny
      ] {$h$};

    \draw[dim_patch]
      ($(winter.south east)+(-0.70,-0.025)$)
      --
      ($(winter.south east)+(-0.10,-0.025)$)
      node[
        dimlabel,
        midway,
        fill=white,
        inner sep=0.75pt,
        font=\tiny
      ] {$w$};

    \draw[dim]
      ($(winter.north east)+(0.075,-0.30)$)
      --
      ($(winter.north east)+(-0.30,0.075)$)
      node[
        midway,
        xshift=1pt,
        yshift=1pt,
        fill=white,
        inner sep=0.5pt,
        font=\tiny
      ] {$C$};

    \draw[
        decorate,
        decoration={brace, raise=3pt}
    ]
      (winter.north west)
      --
      (fall.north east);

    \node[
        font=\normalsize
    ] (INPUT)
      at ($(summer.north)+(0,0.34)$)
      {SITS input};


    \node[
        block_train,
        above left=0.50cm and 0.90cm of INPUT,
        minimum width=2.80cm,
        minimum height=0.55cm
    ] (adapt) {Temporal Adapter};

    \node[
        block,
        above right=0.50cm and 0.90cm of INPUT,
        minimum width=2.80cm,
        minimum height=0.55cm
    ] (pre_TS) {Input Scaling};


    \node[
        block_lora,
        above=0.38cm of adapt,
        minimum width=3.35cm,
        minimum height=0.78cm
    ] (fm) {GFM};

    \node[
        block_train,
        above=0.38cm of pre_TS,
        minimum width=3.35cm,
        minimum height=0.78cm
    ] (ts) {TSViT Encoder}; 


    \node[
        block_train,
        minimum width=3.30cm,
        minimum height=0.58cm
    ] (fuse)
      at ($(fm.north)!0.5!(ts.north)+(0,0.86)$)
      {Feature Fusion};

    \node[
        block_train,
        above=0.32cm of fuse,
        minimum width=3.50cm,
        minimum height=0.58cm
    ] (head) {Segmentation Head};

    \node[
        above=0.36cm of head
    ] (OUT)
      {\includegraphics[width=1.42cm]{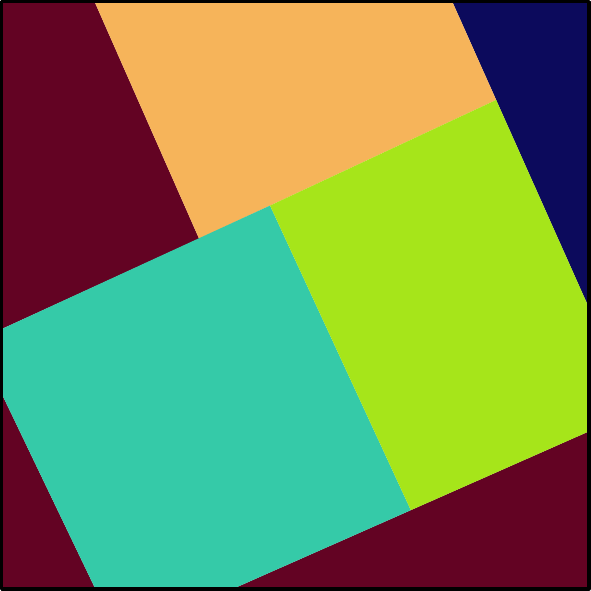}};


    \coordinate (split)
      at ($(INPUT.north)+(0,0.27)$);

    \draw
      (INPUT.north) -- (split);

    \draw[arrow]
      (split) -| (adapt.south);

    \draw[arrow]
      (split) -| (pre_TS.south);

    \draw[arrow]
      (adapt.north) -- (fm.south);

    \draw[arrow]
      (pre_TS.north) -- (ts.south);





    \draw[arrow]
      (fm.north) |- (fuse.west);


    

    \draw[arrow]
      (ts.north) |- (fuse.east);

    \draw[arrow]
      (fuse.north) -- (head.south);

    \draw[arrow]
      (head.north) -- (OUT.south);


    \matrix[
        draw=black,
        line width=0.55pt,
        fill=white,
        anchor=north west,
        inner sep=0.14cm,
        row sep=0.09cm
    ] (leg)
      at ($(head.west)+(-3, 2)$)
    {
        \node[
            block,
            minimum width=1.5cm,
            minimum height=0.3cm,
            font=\footnotesize
        ] {Fixed}; \\

        \node[
            block_train,
            minimum width=1.5cm,
            minimum height=0.3cm,
            font=\footnotesize
        ] {Trained}; \\

        \node[
            block_lora,
            minimum width=1.5cm,
            minimum height=0.3cm,
            font=\footnotesize
        ] {LoRA}; \\
    };


    \end{tikzpicture}%
    }

    \caption{Overview of the proposed framework. The left branch adapts a pretrained GFM using the proposed temporal adapter, while the right branch models temporal dependencies using TSViT. The extracted representations are fused and passed to the segmentation head to generate the final prediction.}
    \label{fig:approach}

\end{figure}

This section presents the proposed framework for semantic segmentation of SITS. First, the problem formulation is introduced. Subsequently, the proposed dual-branch architecture and the feature fusion strategy are described in detail. Fig. \ref{fig:approach} shows an overview of the proposed framework.

\subsection{Problem Formulation}

Let $\mathcal{X}=\{\mathbf{X}_1,\mathbf{X}_2,\ldots,\mathbf{X}_T\}$ denote a SITS consisting of $T$ temporal observations of the same geographical region, where each observation $\mathbf{X}_t\in\mathbb{R}^{H\times W\times C}$ is represented by an image with spatial dimensions $H\times W$ and $C$ spectral bands. The objective is to predict the corresponding semantic segmentation map $\mathbf{Y}\in\{1,\ldots,K\}^{H\times W}$, where $K$ denotes the number of semantic classes. Let $\mathcal{F}_{\theta}$ denote a pretrained GFM with parameters $\theta$. The proposed framework extends $\mathcal{F}_{\theta}$ to multi-temporal semantic segmentation by jointly exploiting transferable representations learned during large-scale pretraining and explicit temporal modeling. To this end, the dual-branch architecture consists of two complementary branches: (1) foundation model branch and (2) temporal modeling branch. The feature representations produced by the two branches are subsequently fused to generate the final segmentation prediction.

\subsection{Dual-Branch Architecture}

The proposed framework consists of two complementary branches that operate on the same input SITS. Given the input sequence $\mathcal{X}=\{\mathbf{X}_1,\mathbf{X}_2,\ldots,\mathbf{X}_T\}$, the foundation model branch aims to preserve the transferable spatial and spectral representations learned during large-scale pretraining, whereas the temporal modeling branch explicitly captures temporal dependencies across the complete image sequence. The foundation model branch first applies the proposed temporal adapter to the input SITS, transforming the complete temporal sequence into a compact representation compatible with the pretrained GFM. Given an input sequence $\mathbf{X}\in\mathbb{R}^{T\times C\times H\times W}$, the temporal adapter learns a mapping $\mathbf{X}_M=a(\mathbf{X})$, where $\mathbf{X}_M\in\mathbb{R}^{T_M\times C\times H_M\times W_M}$ and $T_M$ denotes the number of temporal observations accepted by the selected GFM. Unlike manually selecting a subset of observations, the proposed adapter jointly processes the complete SITS using temporal self-attention to learn a compact temporal representation. The input images are partitioned into non-overlapping $8\times8$ patches and embedded into 32-dimensional tokens. Following the TSViT temporal encoder, the adapter uses two transformer layers with eight attention heads and a per-head dimension of 32. At each spatial location, temporal positional encodings are added, and six learnable tokens are prepended to aggregate observations through temporal self-attention. The six output tokens are flattened, linearly projected to a vector of length $32\times T_M$, and reshaped into a $T_M\times32$ matrix, where $T_M$ is the number of temporal inputs required by the selected GFM. Each token is projected to a vector of length $64\times C$ to reconstruct an $8\times8$ patch with $C$ spectral bands. Patches are reassembled at their original locations and spatially resized for GFM processing. Consequently, each temporal observation in $\mathbf{X}_M$ represents a learned aggregation of the complete input sequence rather than an individual acquisition date. The pretrained GFM is fine-tuned using low-rank adaptation (LoRA) and subsequently processes the temporally adapted image sequence $\mathbf{X}_M$ to extract spatial and spectral feature representations as follows:
\begin{equation}
\mathbf{Z}^{\mathrm{G}}
=
\mathcal{F}_{\theta}(\mathbf{X}_M),
\end{equation}
where $\mathbf{Z}^{\mathrm{G}}\in\mathbb{R}^{N\times D}$ denotes the extracted patch token embeddings, $N$ denotes the number of spatial tokens, and $D$ denotes the embedding dimension. By operating on the temporally adapted sequence rather than the original SITS, the pretrained GFM can exploit information aggregated from all temporal observations while preserving its original architecture. In parallel, the complete SITS is processed by a temporal modeling branch based on TSViT as follows:
\begin{equation}
\mathbf{Z}^{\mathrm{T}}
=
\mathcal{T}_{\phi}(\mathcal{X}),
\end{equation}
where $\mathcal{T}_{\phi}$ denotes the TSViT encoder parameterized by $\phi$. Unlike the foundation model branch, which operates on the temporally adapted image sequence, the temporal modeling branch directly processes the complete SITS and explicitly models temporal dependencies across all observations through temporal self-attention before learning spatial representations. Consequently, the extracted features capture seasonal dynamics and long-range temporal relationships inherent in the image sequence. Although both branches employ self-attention, the foundation model branch extracts pretrained geospatial representations from temporally aggregated observations, whereas the temporal modeling branch learns task-specific temporal and spatial features directly from the complete SITS. The extracted representations are subsequently aligned and integrated by the feature fusion module described in the following subsection.

\subsection{Feature Fusion}

The feature representations extracted by the foundation model branch and the temporal modeling branch provide complementary information for semantic segmentation of SITS. Since the two branches produce features with different embedding dimensions, the extracted representations cannot be directly combined. To address this issue, the proposed framework first projects the foundation model features to the embedding dimension of the temporal modeling branch and subsequently performs transformer-based feature fusion. Let $\mathbf{Z}^{\mathrm{G}}\in\mathbb{R}^{N\times D_G}$ and $\mathbf{Z}^{\mathrm{T}}\in\mathbb{R}^{N\times D_T}$ denote the feature representations extracted by the foundation model branch and the temporal modeling branch, respectively, where $N$ denotes the number of feature tokens, and $D_G>D_T$ are the corresponding embedding dimensions. The features obtained through the foundation model are projected into the embedding space of the temporal branch using a learnable linear projection as follows:
\begin{equation}
\tilde{\mathbf{Z}}^{\mathrm{G}}
=
f_G\left(\mathbf{Z}^{\mathrm{G}}\right),
\end{equation}
where $f_G(\cdot)$ consists of a learnable linear layer followed by a GELU activation. The projection aligns the embedding dimensions and learns a task-relevant transformation of the pretrained GFM features. Although dimensionality reduction may discard some spectral information, the projection is optimized jointly with the fusion module. The projected GFM features $\tilde{\mathbf{Z}}^{\mathrm{G}}$ and the temporal features $\mathbf{Z}^{\mathrm{T}}$ are subsequently grouped according to their corresponding spatial locations and jointly processed by a transformer-based fusion module. Despite its additional complexity, transformer-based fusion is selected for its ability to adaptively model interactions between the two branches, rather than combining their features through element-wise addition or channel-wise concatenation. Specifically, the fusion module consists of two transformer encoder layers that apply self-attention across the tokens originating from both branches, enabling information exchange between the transferable GFM representations and the temporally-aware TSViT representations. The resulting fused representation is given as follows:
\begin{equation}
\mathbf{Z}^{\mathrm{F}}
=
f_{\mathrm{fusion}}
\left(
\tilde{\mathbf{Z}}^{\mathrm{G}},
\mathbf{Z}^{\mathrm{T}}
\right),
\end{equation}
where $f_{\mathrm{fusion}}(\cdot)$ denotes the transformer-based fusion module. Through self-attention, the fused representation jointly captures the transferable knowledge provided by the pretrained GFM and the temporal dynamics learned by the temporal modeling branch. Finally, the fused representation is passed to the segmentation head to generate the pixel-wise semantic prediction as follows:
\begin{equation}
\hat{\mathbf{Y}}
=
f_{\mathrm{seg}}
\left(
\mathbf{Z}^{\mathrm{F}}
\right),
\end{equation}
where $f_{\mathrm{seg}}(\cdot)$ denotes the segmentation head.

\section{Experimental Results}

\subsection{Dataset Description and Design of Experiments}

In the experiments, we have selected the following SITS semantic segmentation datasets to evaluate the proposed framework: 1) PASTIS \cite{garnot2021panoptic} and 2) Sen4AgriNet \cite{sykas2022sentinel}. The PASTIS dataset consists of 2,433 Sentinel-2 image time series acquired over agricultural regions in France with pixel-wise annotations for 18 crop classes. Each sequence contains up to 38 temporal observations collected throughout a growing season. The Sen4AgriNet dataset consists of 5,000 Sentinel-2 image time series acquired over agricultural regions across multiple European countries during 2019 and 2020. Each sequence contains between 30 and 50 observations and is annotated with pixel-wise crop type labels. We utilized the official training, validation, and test splits that were provided for both datasets. PASTIS contains relatively dense and regular temporal observations from a single geographical region, whereas Sen4AgriNet is more challenging due to its greater geographical diversity and irregular temporal sampling.

For all experiments, each SITS is represented using 36 temporal observations covering one year, where each observation corresponds to a 10-day interval. Since the temporal characteristics of the considered datasets differ, different preprocessing strategies are employed. For Sen4AgriNet, the observations are linearly interpolated to a fixed sequence length of 36 timestamps \cite{sykas2022sentinel}. For PASTIS, the observation closest to the center of each 10-day interval is selected \cite{garnot2021panoptic}. Linear interpolation provides regular temporal sampling, although it may smooth short-term spectral changes across longer gaps. Interval-based selection preserves the measured spectral values at the selected dates while omitting some observations. Both approaches provide a consistent sequence length for model training and evaluation. During training, random horizontal and vertical flipping are applied for data augmentation. The proposed framework is optimized using the AdamW optimizer with a weight decay of $0.05$ and a batch size of 4 for 100 epochs. The initial learning rate is set to $10^{-3}$ and optimized using a linear warm-up schedule followed by cosine annealing. To evaluate the general applicability of the proposed framework, experiments are conducted using three representative GFMs: Prithvi, SpectralGPT, and SoftCon. The same temporal adapter, temporal modeling branch, feature fusion module, and training protocol are employed for all backbones to ensure a fair comparison. Following the original implementations, each backbone utilizes its input resolution and normalization strategy. The performance is evaluated using Mean Intersection over Union (mIoU) and F1-score. In addition, the computational efficiency of each approach is assessed by reporting the total number of parameters and multiply accumulate operations (MACs). Moreover, ablation studies are conducted to analyze the contribution of the temporal adapter and temporal modeling branch.

\subsection{Ablation Study}
\label{sec:ablation}

Table~\ref{tab:ablation} presents an ablation study of the proposed framework using the Prithvi backbone under different numbers of temporal observations. The objective is to evaluate the contribution of the pretrained GFM, the proposed temporal adapter, and the temporal modeling branch. Since the pretrained Prithvi model was originally designed to process three temporal observations, the frozen GFM baseline is evaluated only for this setting. For three temporal observations, the frozen GFM achieves 22.00\% mIoU, indicating limited effectiveness for SITS segmentation without temporal adaptation. Introducing the proposed temporal adapter improves the mIoU to 26.20\%, demonstrating that lightweight adaptation helps the GFM exploit temporal information. Nevertheless, the foundation model branch (pretrained GFM + temporal adapter) remains below the temporal modeling branch (29.52\% mIoU), highlighting the importance of dedicated temporal modeling. Combining both branches further increases the mIoU to 30.01\%, outperforming either branch individually. Although the improvement over the temporal modeling branch is modest, it suggests that pretrained spatial and spectral representations provide complementary information, supporting their integration with task-specific temporal features for SITS semantic segmentation.

As the number of temporal observations increases, the performance of both the foundation model branch and the temporal modeling branch consistently improves. The foundation model branch benefits from longer sequences, with the mIoU increasing from 26.20\% using three observations to 46.34\% using 36 observations. Nevertheless, the temporal modeling branch consistently achieves higher performance, highlighting the importance of dedicated temporal modeling. The proposed framework achieves the highest performance across all settings, improving upon the temporal modeling branch by 0.49, 1.53, 1.57, and 0.32 mIoU for 3, 6, 12, and 36 observations, respectively. The largest improvements occur for 6 and 12 observations, suggesting greater complementarity between pretrained GFM features and temporal representations at intermediate sequence lengths. The smaller improvement with 36 observations suggests that the temporal modeling branch captures more of the available temporal information as the sequence becomes denser. These results demonstrate the benefit of combining pretrained spatial and spectral representations with explicit temporal modeling rather than relying on either branch individually.

\begin{table}[t]
\caption{Ablation study of the proposed framework on the PASTIS dataset using the Prithvi backbone under different numbers of temporal observations.}
\label{tab:ablation}
\centering
\setlength{\tabcolsep}{8pt}
\renewcommand{\arraystretch}{1.2}
\begin{tabular}{c c c c c c}
\toprule
&
\multicolumn{3}{c}{\textbf{Components}}
&
\multicolumn{2}{c}{\textbf{Performance}}\\
\cmidrule(lr){2-4}
\cmidrule(lr){5-6}
\textbf{Obs.} &
\makecell{\textbf{Pretrained}\\\textbf{GFM}} &
\makecell{\textbf{Temporal}\\\textbf{Adapter}} &
\makecell{\textbf{Temporal}\\\textbf{Modeling}} &
\textbf{mIoU} &
\textbf{F1} \\
\midrule

\multirow{4}{*}{3}
& \checkmark & $\times$   & $\times$   & 22.00 & 33.29 \\
& \checkmark & \checkmark & $\times$   & 26.20 & 38.26 \\
& $\times$   & $\times$   & \checkmark & 29.52 & 42.54 \\
& \checkmark & \checkmark & \checkmark & \textbf{30.01} & \textbf{43.25} \\
\midrule

\multirow{3}{*}{6}
& \checkmark & \checkmark & $\times$   & 39.22 & 54.34 \\
& $\times$   & $\times$   & \checkmark & 45.27 & 60.57 \\
& \checkmark & \checkmark & \checkmark & \textbf{46.80} & \textbf{62.00} \\
\midrule

\multirow{3}{*}{12}
& \checkmark & \checkmark & $\times$   & 43.12 & 58.36 \\
& $\times$   & $\times$   & \checkmark & 50.84 & 65.53 \\
& \checkmark & \checkmark & \checkmark & \textbf{52.41} & \textbf{66.92} \\
\midrule

\multirow{3}{*}{36}
& \checkmark & \checkmark & $\times$   & 46.34 & 61.29 \\
& $\times$   & $\times$   & \checkmark & 54.93 & 69.48 \\
& \checkmark & \checkmark & \checkmark & \textbf{55.25} & \textbf{69.68} \\
\bottomrule
\end{tabular}
\end{table}

\subsection{Effectiveness of the Proposed Dual-Branch Framework}

\begin{table*}[t]
\caption{Performance and computational complexity of different segmentation configurations on the Sen4AgriNet dataset. \#Params denotes the total number of parameters, Trainable Params denotes the number of trainable parameters, and MACs denotes the computational complexity measured in multiply--accumulate operations. The best result for each metric is highlighted in bold.}
\label{tab:performance}
\centering
\setlength{\tabcolsep}{6pt}
\renewcommand{\arraystretch}{1.3}
\begin{tabular}{lccccccc}
\toprule
\multirow{2}{*}{\textbf{Framework}} &
\multirow{2}{*}{\shortstack{\textbf{Foundation Model}\\\textbf{Branch}}} &
\multirow{2}{*}{\shortstack{\textbf{Temporal Modeling}\\\textbf{Branch}}} &
\multicolumn{2}{c}{\textbf{Performance}} &
\multicolumn{3}{c}{\textbf{Complexity}} \\
\cmidrule(lr){4-5}\cmidrule(lr){6-8}
&
&
&
\textbf{mIoU} $\mathbf{\uparrow}$ &
\textbf{F1} $\mathbf{\uparrow}$ &
\textbf{\#Params (M)} $\mathbf{\downarrow}$ &
\textbf{Trainable (M)} $\mathbf{\downarrow}$ &
\textbf{MACs (G)} $\mathbf{\downarrow}$ \\
\midrule

\multirow{4}{*}{w/o Dual-Branch}
& Prithvi     & --    & 32.29 & 44.27 & 145.0 & 32.3 & 63.24 \\
& SoftCon     & --    & 35.80 & 48.51 & 51.5  & 29.1 & \textbf{13.00} \\
& SpectralGPT & --    & 23.83 & 34.16 & 141.0 & 32.3 & 95.20 \\
& --          & TSViT & 60.44 & 71.23 & \textbf{2.3} & \textbf{2.3} & 98.51 \\
\midrule

\multirow{3}{*}{Proposed Dual-Branch}
& Prithvi     & TSViT & 62.28 & 72.51 & 118.0 & 4.7 & 161.73 \\
& SoftCon     & TSViT & \textbf{62.46} & \textbf{72.84} & 27.7 & 5.3 & 107.31 \\
& SpectralGPT & TSViT & 59.62 & 70.44 & 114.0 & 5.3 & 165.10 \\
\bottomrule
\end{tabular}
\end{table*}

Table~\ref{tab:performance} compares the proposed framework with GFMs and TSViT on the Sen4AgriNet dataset. The GFMs alone achieve substantially lower segmentation performance than the temporal baseline, with mIoU values ranging from 23.83\% to 35.80\%, compared with 60.44\% for the temporal model. Although these models are pretrained on large-scale RS datasets, they operate on a limited number of observations and therefore cannot explicitly exploit temporal dependencies across image sequences. Consequently, directly adapting a GFM to SITS semantic segmentation is insufficient for capturing the temporal dynamics that are essential for accurate crop type classification. Among the evaluated GFMs, SoftCon achieves the highest standalone performance while also requiring the lowest computational complexity. This indicates that its pretrained representations transfer more effectively to agricultural monitoring than those learned by Prithvi and SpectralGPT. The proposed framework consistently improves the standalone foundation models, increasing the mIoU by 29.99\% for Prithvi, 26.66\% for SoftCon, and 35.79\% for SpectralGPT. These substantial improvements demonstrate that the temporal branch successfully compensates for the inability of standalone GFMs to model temporal evolution. At the same time, the pretrained GFM branch provides complementary spatial representations that further enhance feature discrimination. The consistent improvements across all three backbones further indicate that the proposed framework is not tied to a specific foundation model and can effectively leverage diverse pretrained representations. A comparison with TSViT provides additional insights into the contribution of the GFM branch. While the temporal modeling branch alone already achieves strong performance by explicitly modeling long-range temporal dependencies, incorporating pretrained spatial representations further improves the segmentation accuracy when the selected foundation model is sufficiently compatible with the downstream task. In particular, the SoftCon-based framework achieves the highest overall performance, improving the mIoU from 60.44\% to 62.46\%. The Prithvi-based framework also outperforms the temporal modeling branch, achieving an mIoU of 62.28\%. In contrast, the SpectralGPT-based variant remains slightly below the temporal modeling branch despite substantially outperforming its standalone counterpart. This observation suggests that simply incorporating a foundation model is not sufficient to guarantee performance improvements. Instead, the effectiveness of the proposed framework depends on the quality and compatibility of the pretrained spatial representations. SoftCon appears to provide more discriminative spatial features for agricultural scenes, enabling more effective fusion with the temporal information extracted by TSViT.

The complexity analysis highlights the trade-off between segmentation performance and computational cost. The temporal modeling branch alone is the most lightweight configuration, requiring only 2.3~M parameters. Although the proposed framework consistently improves segmentation accuracy across all evaluated backbones, these gains come at the cost of increased computational cost and a larger number of parameters. Among the evaluated GFMs, the SoftCon-based framework provides the best balance between performance and efficiency. It achieves the highest segmentation accuracy while requiring approximately one quarter of the parameters of the Prithvi- and SpectralGPT-based variants. The higher computational complexity of the Prithvi- and SpectralGPT-based variants is due to their more computationally demanding backbone encoders. Although freezing backbone parameters reduces the number of trainable parameters, it does not eliminate their forward-pass computation. Potential strategies to mitigate this overhead include pruning or compressing the backbone and reducing the number of spatial tokens processed by the GFM.

\section{Conclusion}

In this letter, we have proposed a backbone-agnostic dual-branch framework for semantic segmentation of SITS. The proposed framework combines pretrained GFMs with a dedicated temporal modeling branch through a lightweight temporal adapter. The complementary representations are integrated through a learnable feature fusion module, enabling the joint exploitation of pretrained geospatial representations and long-range temporal dependencies. The proposed framework can incorporate different pretrained GFMs without requiring changes to their original architectures. Experimental results obtained on the PASTIS and Sen4AgriNet datasets demonstrate that the proposed framework consistently improves the performance of different GFMs and outperforms a strong temporal modeling baseline. Overall, these findings highlight the effectiveness of the proposed temporal adapter and dual-branch framework for adapting GFMs to SITS. Future work will investigate adaptive temporal compression strategies that can dynamically determine which observations should be preserved or aggregated, allowing the framework to process long SITS.

\section*{Acknowledgment}

This work is supported by the European Union Horizon Project PROTEUS (No. 101296397). The authors would like to thank Dr. Behnood Rasti for the valuable discussions during the initial phase of this work.

\ifCLASSOPTIONcaptionsoff
  \newpage
\fi

\bibliographystyle{IEEEtran}
{\small
\bibliography{refs}}

\end{document}